\documentclass[letterpaper]{article}
\usepackage{aaai2027}
\usepackage[hyphens]{url}
\usepackage{graphicx}
\usepackage{natbib}
\usepackage{caption}
\usepackage[utf8]{inputenc}
\usepackage{booktabs}
\usepackage{amsfonts}
\usepackage{amsmath}
\usepackage{nicefrac}
\usepackage{microtype}
\usepackage{multirow}
\usepackage{subcaption}
\title{Do LLM Agents Know When They Will Fail? Probing Trajectory-Level Outcome Signals in Interactive Decision-Making}

\author{
    Kamal Sherawat,
    Sheng Liu,
    Morteza Ziyadi,
    Ming Jin
}
\affiliations{
}

\begin{document}

\maketitle

\begin{abstract}
Large language models deployed as interactive agents make sequences of decisions in stateful environments. Whether they internally represent how a trajectory will end remains unknown. We show that they do. What is decodable depends on how success and failure are organized in activation space, not on model capability or scale. We probe the residual stream of five models from two families (7B to 72B) on WebShop and ALFWorld trajectories, selecting layers on held-out data and scoring outcomes per trajectory. A centroid-difference probe reaches AUROC 0.577 to 0.851 across all ten model-environment combinations. Layer-0 embeddings stay near chance, so the signal is computed by the model, not inherited from the prompt. A five-part confound protocol rules out prompt length, action identity, task memorization, and task difficulty; under an independent difficulty measure the signal survives stratification into easy, medium, and hard terciles. It emerges within the first three decision steps and follows a severity gradient that holds across models: exploration failures are easiest to detect, near-misses hardest. Activation patching then asks what this representation is for. Substituting a successful trajectory's hidden state into a failing episode and replaying it live in the environment never improves final reward, at either patching scale. The outcome representation behaves as a distributed summary of what the agent has done, not a control variable the agent can steer.
\end{abstract}

\section{Introduction}
\label{sec:intro}


Agents are now widely deployed in interactive, stateful environments to accomplish a wide range of tasks, from online shopping \citep{yao2022webshop} and household navigation \citep{shridhar2021alfworld} to web browsing \citep{zhou2024webarena} and plan execution \citep{liu2023agentbench}, and software engineering \citep{jimenez2024swebench}. Failures build up through a sequence of decisions and steps instead of one, and an early misstep can shape all later steps in a trajectory. This raises two concrete questions that prior work has not answered. \textbf{First}, does an agent's internal representation already encode how a trajectory will end while it is still acting? \textbf{Second}, can the internal representation of a successful trajectory be used to redirect a failing one mid-course? We find that the answer is yes, then no.

Prior work makes the question natural but does not settle it. In single-turn
settings, linear probes on hidden states predict whether an answer will be
correct before generation starts, and separate correct from incorrect reasoning
traces \citep{cencerrado2026correctness,clue2025,gnosis2025}. Multi-step
interaction is structurally different: the outcome depends on decisions the
model has not yet made, conditioned on feedback it has not yet seen. Whether
analogous representations exist under these conditions, and what kind they are,
remains open.

We answer both questions with two complementary methods. First, we run five
models from two families (7B to 72B parameters) as ReAct agents on WebShop and
ALFWorld, extract the last-token hidden state at every layer and decision
step, and train centroid-difference probes to predict trajectory outcome.
Second, we take that representation and try to use it, writing a successful
trajectory's hidden state into a failing one and replaying it live in the
environment. The two methods give opposite
answers, and that contrast is the paper's central finding. Trajectory outcome
is linearly decodable, but the representation that carries it behaves as a
static, distributed summary of what the agent has already done rather than a
running self-assessment it consults, or a control variable that could steer the outcome.

Three lines of evidence build this picture. The signal is real and computed by
the model: validated trajectory-level probes reach AUROC 0.577 to 0.851 across
all ten model-environment combinations, layer-0 embeddings stay at chance
wherever prompts genuinely vary in content, and the signal survives a five-part
confound protocol whose most stringent control stratifies on a leave-one-out
difficulty measure computed from the other four models
(Section~\ref{sec:signal}). The encoding has a characteristic shape: it emerges
within the first three decision steps and then plateaus, separating exploration
failures cleanly while barely distinguishing near-misses from success, and when
deployed as a real-time detector nearly all of its true positives fire at steps
0 to 2. And it is not a causal lever: patching improves final reward in no pair
at either scale, though the patched agents sometimes behave differently, so the
intervention is not inert.

These three threads support a claim about geometry rather than capability.
What is decodable from an agent's hidden states is governed by how success
and failure are organized in activation space, which varies systematically
by environment: best-probe depth shifts by over 40 percentage points between
WebShop and ALFWorld for three of five models. It is not governed by agent
skill or model scale, for which we detect no reliable relationship with
probe readability in either direction across five models
(Supplementary Material, Section C).

Our contributions:

\begin{itemize}
\item \textbf{Existence and robustness.} We demonstrate that LLM
agents linearly encode trajectory outcome while acting, across five models
and two environments, with held-out layer selection and per-trajectory
scoring. The result is defended by a five-part confound protocol whose most
stringent control, leave-one-out task-difficulty stratification, the signal
survives in every tier (Section~\ref{sec:signal}).

\item \textbf{Characterization.} The encoding is temporally emergent but
static in character. It appears within three decision steps, encodes failure
severity rather than fine-grained correctness, and functions as a
trajectory-profile classifier visible from the episode's start rather than a
mid-trajectory diagnostic (Sections~\ref{sec:temporal},
\ref{sec:failure_types}, and~\ref{sec:online_detection}).

\item \textbf{Causal inertness.} Activation patching with live environment
replay finds no evidence the representation is a local causal lever, under
both a broad early intervention and a narrow mid-trajectory one. This is the
strongest available evidence that the encoding summarizes the past rather
than steering the future (Section~\ref{sec:causal}).
\end{itemize}
\section{Related Work}
\label{sec:related}

\paragraph{Probing hidden states for correctness.}
LLM hidden states carry information about output quality that the outputs
themselves do not reveal. \citet{kadavath2022language} predict whether a model
knows an answer from a learned value head, and \citet{burns2023discovering}
recover truthfulness directions without supervision. Related probes read
truthfulness directly from activations \citep{azaria2023internal,marks2024geometry}
and detect hallucination from intrinsic representations
\citep{orgad2025hallucinations}. Closest to our method,
\citet{cencerrado2026correctness} show that a linear probe on pre-generation
activations predicts whether the forthcoming answer will be correct, with
predictive power saturating between the network's midpoint and final layer.
Related probes separate correct from incorrect reasoning trajectories with a
training-free nearest-centroid classifier \citep{clue2025}, read hidden states
and attention jointly for trajectory-level self-awareness \citep{gnosis2025},
or match generative accuracy at sharply lower calibration error
\citep{ping2025}.

All of this work targets single-turn or single-generation settings, where the
outcome is a property of one completed output. We ask whether analogous
representations exist during multi-step interaction, where the outcome depends
on decisions not yet made, and add a question the single-turn literature has
not been positioned to ask: whether such knowledge, once found, can be used.
The answer differs in structure, not just setting: the trajectory signal
emerges only after several decision steps and encodes coarse failure severity
rather than fine-grained correctness. And
writing the success representation into a failing episode never improves reward
(Section~\ref{sec:causal}): knowing and steering come apart.

\paragraph{Skepticism about what probes measure.}
A live debate concerns whether reported probe accuracy reflects genuine
internal self-assessment or merely properties of the input.
\citet{xiao2025gcm} argue the skeptical side: an LLM predicting its own
correctness performs no better than an unrelated model given the same
history, suggesting correctness prediction is a model-agnostic skill rather
than privileged self-knowledge. \citet{ashuach2026masked} complicate this
picture: the apparent absence of self-knowledge is largely an artifact of
inter-model agreement on easy questions, and once evaluation is restricted to
the subset where models disagree, a model's own representations do carry a
genuine advantage on factual tasks. Both bear directly on our setting, where a
probe reading only population-level task difficulty would mimic
self-knowledge without possessing it. Our C5 control isolates exactly this
confound by the same logic Ashuach et al.\ use, stratifying on a leave-one-out
difficulty signal computed from other models, and the trajectory-outcome
signal survives it.

\paragraph{Agent failure analysis.}
Work on why agents fail has so far stayed behavioral. AgentDebug
\citep{zhu2025agentdebug} builds a failure taxonomy using external LLM
judges. \citet{roig2025howfail} and \citet{mehtiyev2026beyond} characterize
failure archetypes through trajectory inspection. Reflexion \citep{shinn2023reflexion} shows agents can improve from verbal
self-feedback. None of this work examines internal representations, so whether the agent itself encodes its impending
failure has remained open. We provide that missing internal view, and our
online-detection result (Section~\ref{sec:online_detection}) connects the two
levels: the internal signal is a trajectory-profile encoding, which is
consistent with failure being legible at the trajectory level rather than
the step level.

\section{Experimental Framework}
\label{sec:framework}

\subsection{Environments and Models}
\label{sec:envmodels}

WebShop \citep{yao2022webshop} is a simulated e-commerce environment with
1.18M products. The agent searches, browses, selects options, and purchases.
Reward $r \in [0,1]$ reflects attribute match quality. ALFWorld
\citep{shridhar2021alfworld} is a text-based household environment with six
task types; the agent navigates rooms, manipulates objects, and uses
appliances.

We evaluate five models spanning two families: Qwen2.5-7B-Instruct (28
layers), Qwen3-8B (36 layers), Qwen2.5-72B-Instruct-AWQ (80 layers),
Llama-3.1-8B-Instruct (32 layers), and Llama-3.3-70B-Instruct-AWQ (80
layers). All use identical ReAct prompting \citep{yao2023react} on the same
1{,}500 WebShop and 187 ALFWorld tasks.

\subsection{Probing Methodology}
\label{sec:probing}

Following \citet{cencerrado2026correctness}, we use centroid-difference probes;
\citet{marks2024geometry} show that difference-in-means directions generalize as
well as more expressive probes while being more causally implicated in outputs.
For each trajectory step, we extract the last-token hidden state
$\mathbf{h}^{(\ell)} \in \mathbb{R}^D$ at every layer
$\ell \in \{0, 1, \dots, L\}$ during a forward pass. Let $\mathcal{S}$ and
$\mathcal{F}$ denote the sets of hidden states from successful and failed
trajectories in the training split. At each layer $\ell$, we compute
\begin{equation}
\boldsymbol{\mu}_s^{(\ell)} = \frac{1}{|\mathcal{S}|}
  \sum_{\mathbf{h} \in \mathcal{S}} \mathbf{h}^{(\ell)}, \quad
\boldsymbol{\mu}_f^{(\ell)} = \frac{1}{|\mathcal{F}|}
  \sum_{\mathbf{h} \in \mathcal{F}} \mathbf{h}^{(\ell)}, \quad
\mathbf{d}^{(\ell)} = \boldsymbol{\mu}_s^{(\ell)} - \boldsymbol{\mu}_f^{(\ell)}.
\end{equation}
The outcome direction $\mathbf{d}^{(\ell)}$ defines a linear classifier: a
held-out example $\mathbf{h}$ receives score
$s(\mathbf{h}) = \mathbf{h} \cdot \mathbf{d}^{(\ell)}$, with higher scores
indicating success. We evaluate discrimination via AUROC, the probability that a held-out
successful state scores above a held-out failed one.

We report centroid AUROC as our headline metric throughout. Unlike a learned
weight vector, the centroid direction $\mathbf{d}^{(\ell)}$ is a
difference-of-means with a direct interpretation as a candidate success
direction, which is exactly the object we write into the model's forward
pass for the activation-patching experiments in Section~\ref{sec:causal}.
Class-weight-balanced logistic regression serves as a secondary, more flexible
linear classifier and often outperforms the centroid, sharply so on ALFWorld.
We report it alongside the centroid in every table as the ceiling a more
expressive linear classifier reaches on the same representation.

\subsection{Layer Selection and Trajectory-Level Scoring}
\label{sec:validation}

Two choices govern every probing number we report, and both correct a bias
present in a naive pipeline.

First, we select the probing layer on a held-out validation split, never on
the test split, using a 60/20/20 task-level partition across five seeds
$\{42, 123, 456, 789, 2024\}$. Selecting the best of roughly 80 layers by test
AUROC directly is a form of selection-on-test, so we report that uncorrected
variant alongside ours to quantify the inflation
(Sections~\ref{sec:signal} and~\ref{sec:cross_env}).

Second, our headline AUROC is computed per trajectory, not per step: we
aggregate each trajectory's test-split step scores to their mean before
computing AUROC. Because failing trajectories run longer, step-pooling
over-weights them relative to the trajectory-level claim the paper makes. The
two give different numbers in different directions across models, so we report
both. Full protocol details are in the supplementary material.

\section{Results}
\label{sec:results}

\subsection{The Signal Exists and Is Not a Confound}
\label{sec:signal}

\begin{figure}[tb]
  \centering
  \includegraphics[width=0.95\columnwidth]{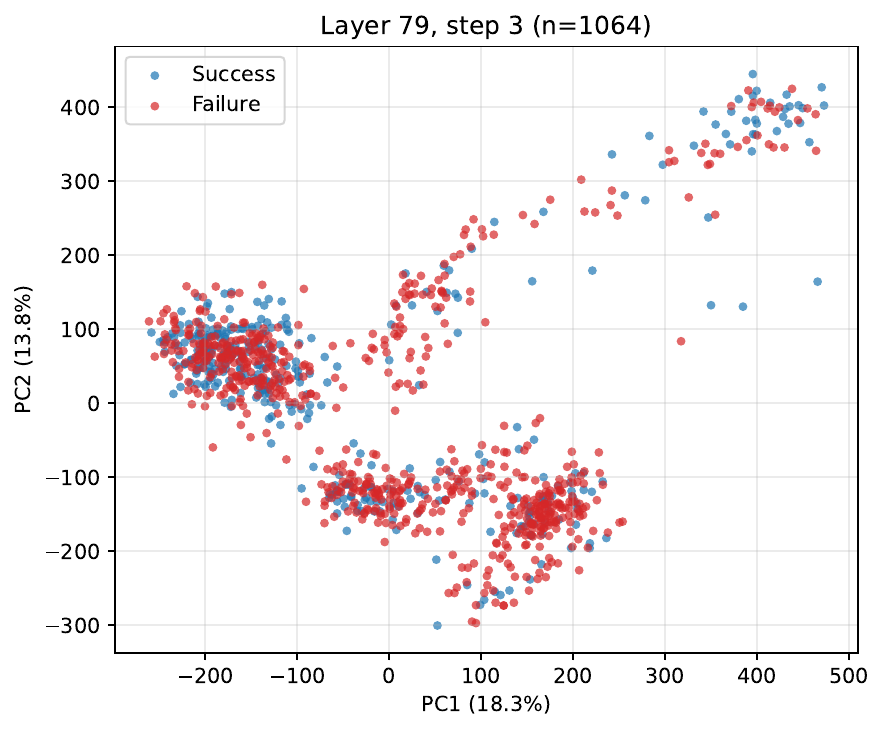}
  \caption{\textbf{PCA projection of Qwen2.5-72B layer-79 hidden states} on WebShop at decision step 3, colored by trajectory outcome (blue: success, red: failure). Successful and failed trajectories occupy partially distinct but heavily overlapping regions, consistent with the moderate separability the probe achieves at this layer.}
  \label{fig:pca}
\end{figure}

An agent's internal state does encode trajectory outcome while it is still acting, and the signal is robust to five alternative explanations we examine. Table~\ref{tab:webshop_main} reports centroid probe results on WebShop across five models and five seeds. Trajectory-level AUROC ranges from 0.577 (Llama-3.3-70B) to 0.711 (Llama-3.1-8B), with logistic regression AUROC reaching up to 0.767 (Qwen3-8B). The gap between Leaky and Validated selection is small (0.000 to 0.016), so the best layer is stable across seeds and selection method. Figure~\ref{fig:pca} visualizes PCA results of layer-79 hidden states from successful and failed trajectories of Qwen2.5-72B at step 3, by which point the signal has emerged (Section~\ref{sec:temporal}). The two classes occupy partially distinct regions, with the substantial overlap expected at this level of separability.

\begin{table}[tb]
  \caption{\textbf{WebShop probing results} (1,500 tasks per model, 5 seeds). \emph{Leaky} selects the layer by argmax test AUROC (reproduces what an uncorrected pipeline reports); \emph{Validated} selects the layer on a held-out validation split and reports test AUROC only at that fixed layer; \emph{Traj.-level} aggregates each trajectory to one score before computing AUROC, at the validated layer.}
  \label{tab:webshop_main}
  \centering
  \footnotesize
  \setlength{\tabcolsep}{2pt}
  \begin{tabular}{lccccc}
    \toprule
    & \textbf{Q2.5 7B} & \textbf{Qw3 8B} & \textbf{L3.1 8B} & \textbf{Ll3.3 70B} & \textbf{Q2.5 72B} \\
    \midrule
    WebShop SR & 22.8\% & 23.7\% & 30.3\% & 28.3\% & 35.1\% \\
    \midrule
    Leaky (argmax) & .625\tiny{$\pm$.027} & .695\tiny{$\pm$.021} & .648\tiny{$\pm$.017} & .586\tiny{$\pm$.007} & .708\tiny{$\pm$.011} \\
    Validated & .618\tiny{$\pm$.030} & .679\tiny{$\pm$.022} & .647\tiny{$\pm$.020} & .576\tiny{$\pm$.008} & .703\tiny{$\pm$.013} \\
    Traj.-level & .638\tiny{$\pm$.038} & .678\tiny{$\pm$.022} & \textbf{.711}\tiny{$\pm$.023} & .577\tiny{$\pm$.049} & .643\tiny{$\pm$.014} \\
    Logistic & .691\tiny{$\pm$.025} & \textbf{.767}\tiny{$\pm$.023} & .656\tiny{$\pm$.009} & .637\tiny{$\pm$.007} & .708\tiny{$\pm$.015} \\
    \bottomrule
  \end{tabular}
\end{table}

The five checks below rule out explanations that have nothing to do with the internal representation of a trajectory. 

One concern is that the signal is already present in raw input text rather than computed by the model. We probe layer 0 at later steps where prompts genuinely differ. The results are shown in Table~\ref{tab:temporal} (column 2 "\texttt{L0 AUROC}"). We see that the AUROC stays within 0.02 of chance through steps 1 to 5, while the layer-79 advantage grows to +0.12 by step 3 (column 3 "\texttt{L79 AUROC}"). This validates that the signal is computed during the forward pass, not inherited from the input.
\begin{table}[tb]
  \caption{\textbf{Content-controlled temporal analysis} (Qwen2.5-72B, WebShop, 5-seed mean). Layer 0 and prompt length remain at chance within step buckets. Pooling all steps as independent points instead gives a token-count AUROC of 0.628, a Simpson's paradox discussed in Section~\ref{sec:signal}. $*$ marks buckets where the gap is significant at $p<0.05$ (paired one-sample $t$-test on the five per-seed gaps, Bonferroni-corrected across the five buckets tested).}
  \label{tab:temporal}
  \centering
  \small
  \begin{tabular}{lccccc}
    \toprule
    Step & \shortstack{L0\\AUROC} & \shortstack{L79\\AUROC} & \shortstack{Length\\AUROC} & \shortstack{Gap\\(L79$-$L0)} & Sig.? \\
    \midrule
    0 & .506 & .477 & .518 & $-$.029 & \\
    1 & .520 & .547 & .522 & +.027 & \\
    2 & .510 & .575 & .517 & \textbf{+.065} & $*$ \\
    3 & .491 & .611 & .481 & \textbf{+.120} & $*$ \\
    4--5 & .502 & .618 & .482 & \textbf{+.117} & $*$ \\
    \bottomrule
  \end{tabular}
\end{table}

A second concern is prompt length. Failing trajectories often accumulate longer prompts, so token count alone might predict outcome. Pooling all steps as independent points, the AUROC of token count is 0.628, but within any fixed step bucket it falls between 0.48 and 0.52 (as shown in the fourth column of Table~\ref{tab:temporal} "\texttt{Length AUROC}"). The pooled number is a Simpson's paradox: failing trajectories appear disproportionately at late steps where prompts are long regardless of outcome.

A third concern is that the action the agent takes after the probed step correlates with outcome. At the final layer the model is preparing that action, so a probe merely predicting action type would be trivial. We restrict the probe to \texttt{click\_product} steps, where the action is held constant, at each model's own best validated layer (single seed 42), and compare against a one-hot action-type-only logistic baseline (Table~\ref{tab:action_type}). Three of the five models exceed that baseline, indicating the representation carries trajectory information beyond the next action. Two do not, including our primary probing target Qwen2.5-72B, where action identity alone explains more of the outcome than the residual stream does once action type is fixed. We report the mixed result rather than the favorable subset. This heterogeneity is itself consistent with the paper's central account, that what is decodable is a property of a model's representational geometry rather than a uniform fact about the setting.

\begin{table}[tb]
  \caption{\textbf{Within-\texttt{click\_product} AUROC vs.\ an action-type-only baseline}, all five models, seed 42. ``Favorable'' means the representation-based probe exceeds what action identity alone predicts; two of five models do not clear this bar.}
  \label{tab:action_type}
  \centering
  \small
  \setlength{\tabcolsep}{2pt}
  \begin{tabular}{lcccc}
    \toprule
    Model & Layer & Within-type & Type-only baseline & Favorable? \\
    \midrule
    Qwen2.5-7B & 27 & 0.667 & 0.614 & yes \\
    Qwen3-8B & 36 & 0.595 & 0.693 & \textbf{no} \\
    Llama-3.1-8B & 32 & 0.649 & 0.589 & yes \\
    Llama-3.3-70B & 80 & 0.588 & 0.560 & yes \\
    Qwen2.5-72B & 79 & 0.611 & 0.649 & \textbf{no} \\
    \bottomrule
  \end{tabular}
\end{table}

A fourth concern is task memorization. We use a five-seed, task-level 60/20/20 split throughout, and the results are stable across seeds.

Every control above rules out a trivial \emph{textual} confound. None of them rules out the probe simply reading how hard a task is, independent of anything the agent does. As using the model's own outcome to define difficulty would be circular, we score each WebShop task's difficulty as the fraction of the \emph{other four} models that failed it (leave-one-out), and evaluate on Qwen2.5-72B's layer-79 trajectory-level score across five seeds. The probe score correlates weakly with difficulty (Spearman $\rho=-0.18$, $p=0.002$; difficulty explains under 4\% of score variance), as expected since harder tasks are failed more often by the probed model too. Critically, \textbf{AUROC survives stratification into difficulty terciles}: easy tasks $0.72\pm.05$, medium $0.60\pm.05$, hard $0.59\pm.04$ ($n\approx$57/86/156 trajectories per stratum, with 48/40/17 successes). Even in the hardest tier, tasks where all four of the other models failed, the probe still separates success from failure above chance. The signal is not a difficulty detector in disguise.

\subsection{Temporal Emergence and Inter-Layer AUROC Variance}
\label{sec:temporal}
\begin{figure}[tb]
  \centering
  \includegraphics[width=0.95\columnwidth]{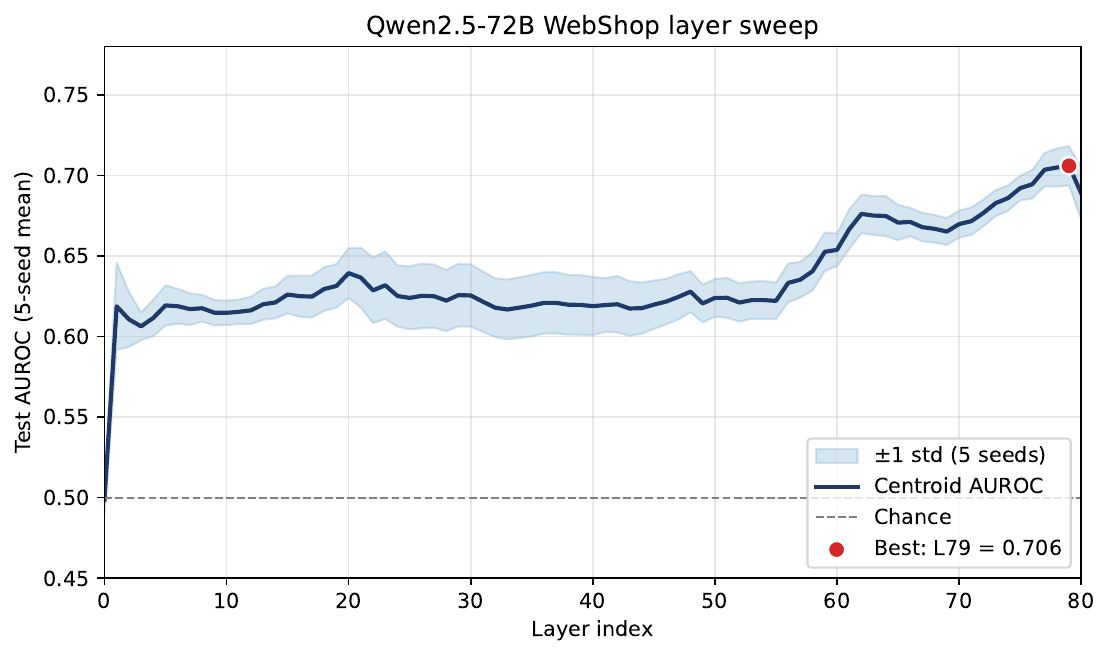}
  \caption{\textbf{Layer sweep} for Qwen2.5-72B on WebShop. AUROC jumps from chance (0.498) at layer 0 to 0.619 within a single layer, plateaus through the middle $\sim$70\% of the network, then rises a further +0.09 in the final quarter to peak at 0.706 (layer 79, argmax-on-test shown for visualization; see Table~\ref{tab:webshop_main} for the validated estimate). Shaded regions show $\pm$1 std across 5 seeds.}
  \label{fig:layer_sweep}
\end{figure}

\begin{figure}[tb]
  \centering
  \includegraphics[width=0.95\columnwidth]{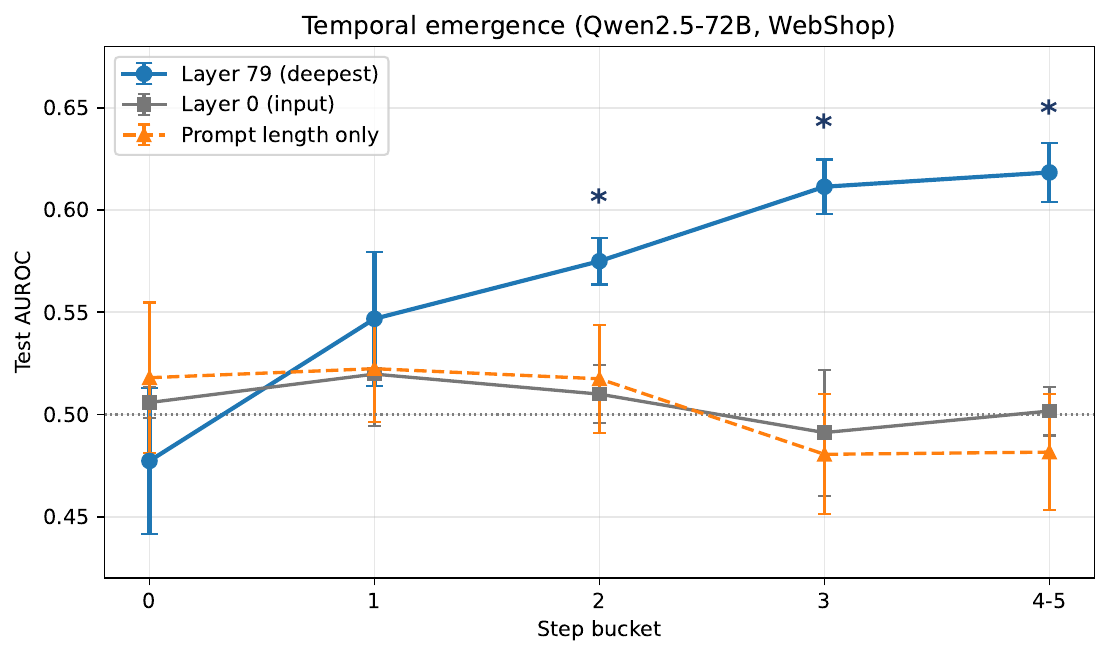}
  \caption{\textbf{Temporal emergence} of the trajectory-outcome signal (Qwen2.5-72B, WebShop). Layer 79 AUROC (blue) rises from chance at step 0 to 0.618 at steps 4--5, while layer 0 (gray) and prompt length (orange, dashed) remain at chance within every step bucket. The computation gap becomes significant at step 2 ($*$).}
  \label{fig:temporal}
\end{figure}

Figure~\ref{fig:temporal} and Table~\ref{tab:temporal} present the content-controlled analysis: at each step bucket we compare AUROC at layer 0 (raw input), layer 79 (deepest), and prompt-length-only.

Layer 0 stays at chance ($\sim$0.50) at every step. Layer 79 rises from 0.477 (step 0) to 0.618 (steps 4--5), with the computation gap becoming significant at step 2 (+0.065) and growing to +0.120 at step 3. Significance is assessed by a paired one-sample $t$-test on the five per-seed (L79$-$L0) gaps at each bucket, Bonferroni-corrected across the five buckets tested (steps 2, 3, and 4--5: corrected $p=0.002$, $0.016$, $0.003$; steps 0 and 1: $p=1.0$, not significant). The agent progressively develops trajectory-outcome awareness through interaction.

Figure~\ref{fig:layer_sweep} shows the layer-by-layer profile for Qwen2.5-72B, and its shape is not what a smooth developmental account would predict. Most of the discriminative power, 0.619 of the eventual 0.706 or roughly 85\% of the gain over chance, is present after a single transformer layer. AUROC then \emph{plateaus} for the next $\sim$55 layers (0.61--0.64, no improvement) before a second, distinct rise in the final quarter (layers $\sim$60--79) adds the remaining +0.09. This two-stage shape, early extraction then a long inert stretch then late refinement, is a different mechanistic story than smooth deep composition, and different from single-turn correctness probing, where predictive power saturates between the midpoint and final layer~\citep{cencerrado2026correctness} without this sharp initial jump.

\subsection{Failure-Type Decomposition}
\label{sec:failure_types}
\begin{figure}[tb]
  \centering
  \includegraphics[width=0.95\columnwidth]{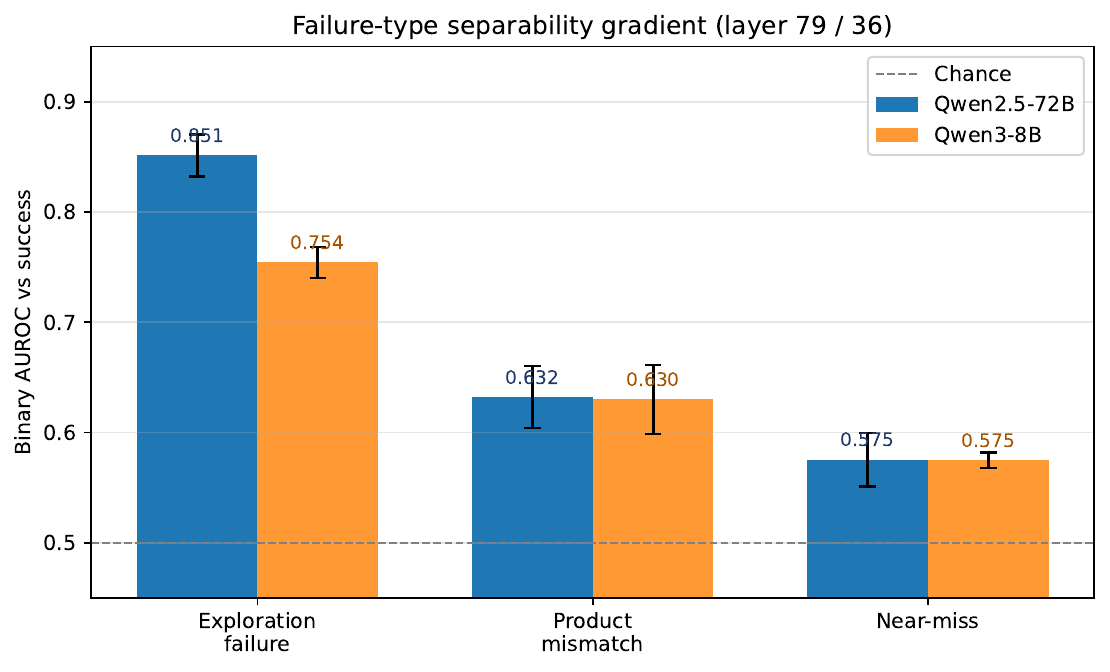}
  \caption{\textbf{Failure-type separability from success} (binary centroid AUROC, layer 79/36). The gradient from exploration failure (0.851) through product mismatch (0.632) to near-miss (0.575) is stable across models; a nonlinear probe confirms near-miss is a genuine ceiling, not a linear-classifier artifact (Section~\ref{sec:failure_types}).}
  \label{fig:failure_types}
\end{figure}

We label failed WebShop trajectories as \textit{exploration failure} (never bought; 4--17\% of failures), \textit{product mismatch} (wrong product, $r < 0.4$), or \textit{near-miss} ($r \geq 0.4$; 54--69\% of failures). Figure~\ref{fig:failure_types} shows binary AUROC for each type versus success. The severity gradient is stable across models: exploration failure is cleanly separable (0.851 for 72B, 0.754 for 8B), product mismatch is moderate (0.632, 0.630), and near-miss sits at the boundary (0.575, 0.575).

The near-miss ceiling is genuine, not a linear-probe artifact. A nonlinear MLP probe (one hidden layer, 128 units) on the identical layer-79 representation reaches only 0.598 $\pm$ 0.027 AUROC on near-miss vs.\ success, barely above the linear centroid's 0.575 and well within the model-agreement noise band. The representation captures coarse trajectory quality but not fine-grained attribute matching: the model knows when it is lost, not when it is subtly wrong.

\subsection{Cross-Environment Analysis: ALFWorld}
\label{sec:cross_env}
\begin{figure}[tb]
  \centering
  \includegraphics[width=0.95\columnwidth]{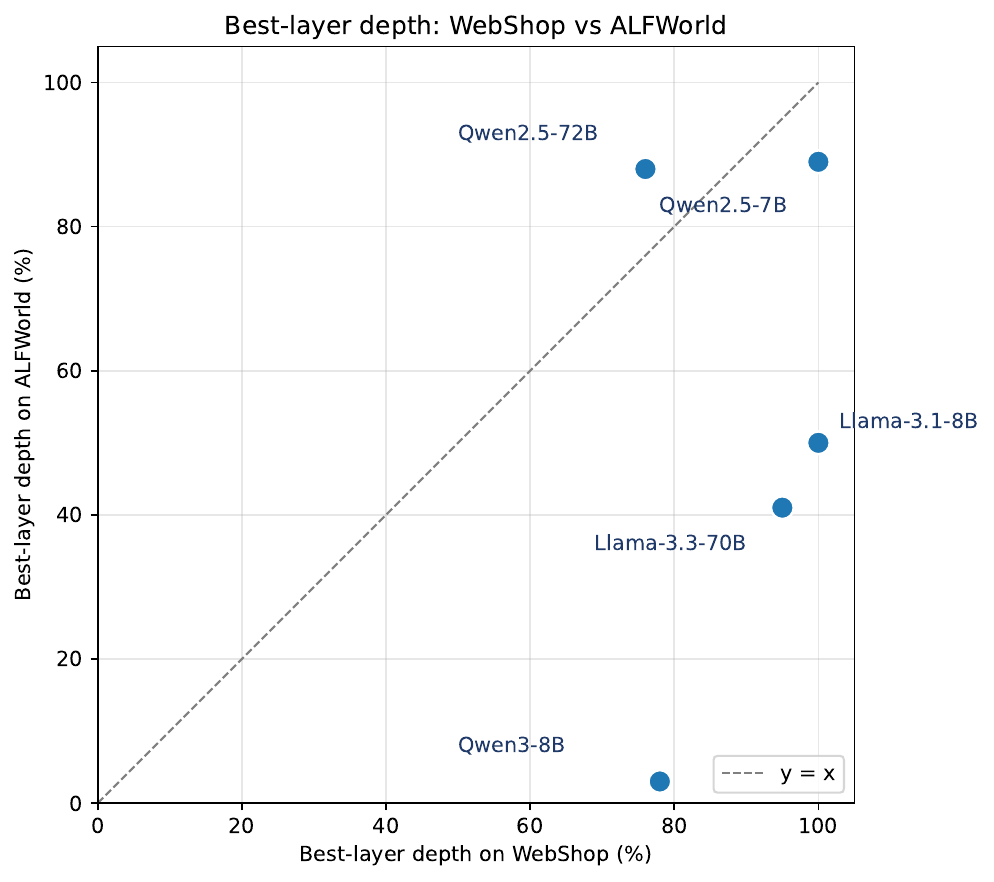}
  \caption{\textbf{Best-layer depth comparison} across environments. Points below the diagonal indicate shallower ALFWorld optima. Four of five models peak at substantially shallower depths on ALFWorld.}
  \label{fig:depth}
\end{figure}

\begin{table}[tb]
  \caption{\textbf{ALFWorld probing results} (187 tasks per model, 5 seeds). Same three-variant protocol as Table~\ref{tab:webshop_main}. Positives/negatives in the test split per seed are small (e.g.\ Llama-3.1-8B: 6 successes, 32 failures); see discussion below.}
  \label{tab:alfworld}
  \centering
  \footnotesize
  \setlength{\tabcolsep}{2pt}
  \begin{tabular}{lccccc}
    \toprule
    & \textbf{Q2.5 7B} & \textbf{Qw3 8B} & \textbf{L3.1 8B} & \textbf{Ll3.3 70B} & \textbf{Q2.5 72B} \\
    \midrule
    SR & 34.8\% & 54.5\% & 15.0\% & 57.2\% & 70.1\% \\
    Pos/neg & 13/24 & 20/17 & \textbf{6/32} & 21/16 & 26/11 \\
    \midrule
    Leaky & .701\tiny{$\pm$.053} & .703\tiny{$\pm$.035} & .690\tiny{$\pm$.039} & .695\tiny{$\pm$.032} & .742\tiny{$\pm$.015} \\
    Validated & .647\tiny{$\pm$.059} & .682\tiny{$\pm$.027} & \textbf{.580}\tiny{$\pm$.107} & .675\tiny{$\pm$.028} & .704\tiny{$\pm$.048} \\
    Traj.-level & .776\tiny{$\pm$.081} & .764\tiny{$\pm$.070} & .652\tiny{$\pm$.152} & \textbf{.822}\tiny{$\pm$.033} & \textbf{.851}\tiny{$\pm$.043} \\
    Logistic & .751\tiny{$\pm$.046} & \textbf{.863}\tiny{$\pm$.027} & .826\tiny{$\pm$.056} & .772\tiny{$\pm$.038} & .837\tiny{$\pm$.021} \\
    \bottomrule
  \end{tabular}
\end{table}

We replicate the framework on 187 ALFWorld tasks with all five models (Table~\ref{tab:alfworld}). The signal exists across all five, but two structural differences from WebShop emerge (Figure~\ref{fig:depth}).

First, the leaky-vs-validated gap, small on WebShop, is substantial here: inflation from argmax-on-test layer selection ranges from +0.020 (Llama-3.3-70B) to \textbf{+0.110 for Llama-3.1-8B} (leaky 0.690 $\to$ validated 0.580), the cell with only 6 positive test tasks per seed. At that sample size the validated layer itself is unstable across seeds (selected layers range from 0 to 18, including the degenerate embedding layer in one seed), and the validated AUROC's std (0.107) is roughly five times WebShop's typical seed variability. We read this cell as underpowered rather than as evidence the signal is absent for Llama-3.1-8B on ALFWorld: its trajectory-level AUROC (0.652) is still above chance, but neither number is a precise estimate. The other four cells are comparatively stable and show trajectory-level AUROC \emph{exceeding} the validated step-level number in every case (up to 0.704$\to$0.851 for Qwen2.5-72B), the opposite of WebShop's mixed pattern, a further sign that pooling behavior is environment-dependent.

\textbf{Systematic depth shift.} Best layers cluster at 76--100\% depth on WebShop but range from 3\% to 89\% on ALFWorld, shifting by over 40 percentage points for three models. ALFWorld's structured observations appear to allow shallower resolution, while WebShop's multi-attribute matching requires deeper computation.

\textbf{Different confound structure.} On ALFWorld, prompt length is informative within steps (AUROC 0.55--0.64) and layer-0 AUROC rises across steps (0.49 to 0.65), unlike WebShop where both remain at chance. The computation gap is positive throughout (+0.07 to +0.10) but does not reach significance at 187 tasks. The environment's observation structure shapes what a probe can extract, which is why the full confound protocol must be re-run per environment.

\subsection{Online Detection Simulation}
\label{sec:online_detection}
\begin{figure}[tb]
  \centering
  \includegraphics[width=0.95\columnwidth]{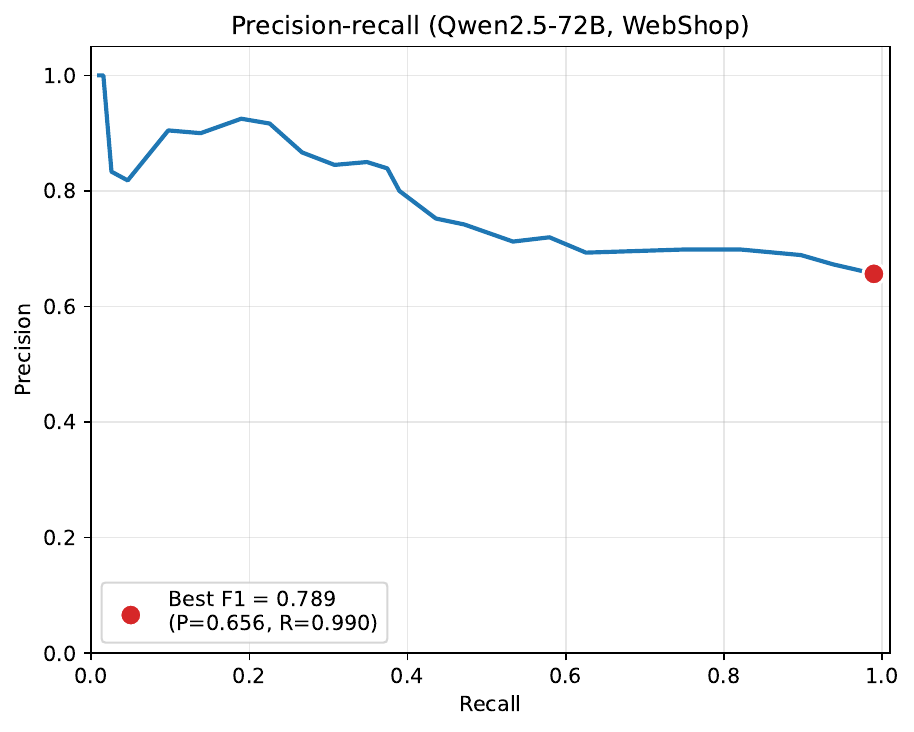}
  \caption{\textbf{Online detection simulation} (Qwen2.5-72B, WebShop). Best F1 = 0.789 at recall 0.990, but precision is only 0.656 against a base failure rate of 0.650. Separately, 99.5\% of true-positive triggers fire at steps 0--2, so the probe classifies trajectory profiles rather than mid-trajectory deterioration.}
  \label{fig:detection}
\end{figure}

We deploy the probe as a real-time failure detector (Figure~\ref{fig:detection}). At the best-F1 threshold, 99.5\% (Qwen2.5-72B) and 100\% (Qwen3-8B) of true-positive detections fire at steps 0--2. The probe operates as a population-level trajectory-profile classifier rather than a mid-trajectory diagnostic. Its practical value is limited: at the best-F1 operating point, precision is 0.656 against a base failure rate of 195/300 $=$ 0.650 in the same test set, indistinguishable from always predicting failure.

\subsection{Causal Validation via Activation Patching}
\label{sec:causal}

The second question is whether the internal representation can be used to redirect a failing trajectory toward success. We show that the answer is no. We test this directly with activation patching \citep{vig2020causal,meng2022locating,heimersheim2024patching} on Qwen2.5-72B, substituting a successful donor trajectory's hidden state into a failing recipient trajectory's forward pass at a matched decision point, then observing whether behavior shifts toward success.

\paragraph{Representation and method.}
Patching targets $\mathbf{h}^{(79)}$, the output of transformer layer 78 (equivalently \texttt{hidden\_states[79]}), matching the layer on which the probe in Section~\ref{sec:signal} is fit. The substituted value is written only into the forward pass over the prompt (sequence length $>1$). Autoregressive decoding steps under KV-caching are left untouched, since patching them would repeatedly overwrite every generated token with the same fixed donor state. We additionally verify the probed representation is not an artifact of the raw, non-chat-templated text used for extraction: a centroid probe on the fully chat-templated, multi-turn conversation the agent actually conditions on when acting reaches AUROC 0.622 on a held-out split, confirming the decision-time representation itself is separable, not only its simplified extraction proxy. We run two interventions, with pairs matched by token count within each of five action types. The primary one patches 19 layers (60 to 78) simultaneously at the first decision step, the setting best positioned to let an intervention propagate through the remaining network depth and downstream generation. The secondary one patches only the single probed layer at whatever step the matched pair falls on. A null result here is close to expected since almost no depth remains downstream. For each, we replay the recipient's recorded actions verbatim up to the matched step, then let the agent complete the episode. An unpatched control run through the identical replay-and-continue pipeline confirms it reproduces recorded reward faithfully.

\paragraph{Behavioral sensitivity.} Across 20 matched failing/successful pairs spanning all five action types (search, navigation, click-product, click-option, buy; token-length-matched within 200 tokens), patching the donor's layer-79 state changes the model's greedy continuation in 35\% of pairs, though the parsed action itself changes in only 10\%; click-option pairs show no sensitivity at all (0/4). The intervention reaches behavior, but weakly.

\paragraph{Causal effect on reward.} We test whether patching changes the actual trajectory outcome by replaying each recipient's recorded actions verbatim in the live WebShop environment up to the matched step, then letting the (unpatched) agent complete the episode from a patched forward pass at that one step. Across 9 pairs of the broad, early setting, patching has no effect on final reward: 0/9 improve and 0/9 worsen, with an exact (Clopper--Pearson) 95\% interval on the improved fraction of $[0.000, 0.336]$. Two of the nine pairs do produce genuinely different action sequences after patching (one reaches the same purchase via a shorter path; one visits product pages instead of looping on search, then exhausts the step budget before purchasing), so the intervention is not inert, but neither behavioral change converts to reward. Replay fidelity is slightly weaker for this early-step setting (mean reward deviation 0.037 across 9 pairs), since patching at step 0--1 leaves more of the trajectory to be regenerated live rather than replayed from the record.

The narrower single-layer, mixed-step test (12 pairs) agrees: 0/12 improve and 1/12 worsens, improved-fraction interval $[0.000, 0.265]$. Its unpatched control reproduces each trajectory's recorded reward exactly (mean absolute deviation 0.0 across 12 pairs), confirming the replay-and-continue pipeline is faithful, and a bootstrap 95\% confidence interval on its mean reward delta, $[-0.083, 0.000]$, is entirely non-positive. We report both settings but treat the broad, early test as the more informative one, since it patches where the signal is most readable and where a real effect would have the most room to manifest.

\paragraph{Interpretation.} Trajectory outcome is linearly decodable (Section~\ref{sec:signal}), yet we find no evidence of a local causal lever at the layers and step where the signal is most readable: overwriting the representation that predicts failure, broadly and early, does not make the agent behave more like a successful trajectory. This is consistent with the signal being a distributed, front-loaded summary of information already present in the token history, the search queries issued, the products viewed, the options selected, rather than a single causally pivotal direction the model consults at decision time. We stop short of a stronger claim: the single-layer setting has little remaining depth to propagate through by construction, and even our broad test rests on only $n=9$ pairs, a small sample to hang a null result on.

\section{Discussion}
\label{sec:discussion}

\paragraph{Decodable but not steerable.}
The paper's central result is a contrast between reading and writing. The
outcome direction is linearly decodable across all ten model-environment
cells (Section~\ref{sec:signal}), yet writing that same direction into
a failing trajectory and replaying it live never improves reward
(Section~\ref{sec:causal}). The most economical account of both facts is that
the signal is a distributed, front-loaded summary of what the agent has
already done rather than a pivotal variable the policy consults at decision
time.
This is consistent with the online-detection result
(Section~\ref{sec:online_detection}): nearly all detections fire in the first
three steps, so the representation encodes what kind of trajectory the agent
is on, not how the trajectory is deteriorating. Read together, decodability,
front-loaded detection, and causal inertness describe a single object, a
static trajectory profile, seen from three angles.

\paragraph{What the signal is, and is not.}
The signal is a composite that varies by model and environment. On WebShop it
reflects trajectory state beyond action identity for three of five models,
but not for Qwen3-8B or Qwen2.5-72B, where action type alone explains more of
the outcome once it is held fixed (Section~\ref{sec:signal}). On
ALFWorld it is more entangled with observation structure. Across both it
captures coarse quality but not fine detail, and a nonlinear probe confirms
the near-miss ceiling is representational rather than an artifact of linearity
(Section~\ref{sec:failure_types}). The agent knows
when it is lost, not when it is subtly wrong.

\paragraph{Geometry, not capability.}
What governs how readable this signal is turns out to be representational
geometry, how success and failure are organized in activation space, rather
than agent skill or model scale. We are careful about what supports this
claim. It does not rest on cross-model rank correlations, which at five models
detect no reliable relationship between success rate and probe readability in
either direction, with point estimates in fact weakly positive
(Supplementary Material, Section C). It rests instead on results that hold within
a single model: the environment-dependent depth profile
(Section~\ref{sec:cross_env}) and the activation-patching null
(Section~\ref{sec:causal}). Best-layer depth is therefore a fact about
task structure rather than a property of the model, and a probe tuned on one
environment transfers neither its layer choice nor its confound assumptions to
another. A practical corollary follows regardless of which way the weak
cross-model trend points: probing results cannot guide model selection for
agent deployment, because what a probe can read from a model is not a proxy for
how well that model acts.

\paragraph{Comparison to single-turn probing.}
Our validated trajectory-level AUROC, 0.577 to 0.851 across all ten cells, is
generally below the best-case $\sim$0.88 reported for pre-generation
factual-correctness prediction on some model-dataset combinations
\citep{cencerrado2026correctness}, though the ranges overlap at the top. The typical gap is expected: trajectory
outcome depends on decisions the model has not yet made, which is inherently
harder to anticipate than the correctness of a completed answer. The temporal
emergence pattern, absent at step 0 and significant by step 3, has no analogue
in the single-turn setting and marks the phenomenon as qualitatively distinct
rather than a weaker version of the same thing.

\section{Conclusion}
\label{sec:conclusion}

LLM agents internally represent how a trajectory will end while they are still
acting. The representation is computed during the forward pass rather than
inherited from the prompt, emerges within the first three decision steps, and
generalizes across two model families and two environments while encoding a
stable gradient of failure severity. It survives the most direct alternative
explanation we could construct, that the probe merely reads task difficulty
(Section~\ref{sec:signal}).

But knowing and steering come apart. The signal is not useful as an online
detector, and overwriting it redirects no failing episode toward success. What
the agent carries is a decodable summary of what it has already done, not a
control variable it consults or that we can act through. With five models we
cannot claim capability and probe readability are decoupled, and we say so
rather than report the more striking claim our pairwise comparisons first
suggested. What the evidence does support holds within a single model: the
environment-dependent depth profile and the activation-patching null. That
probing results depend so heavily on the environment, and reveal so little
about how well an agent acts, is itself the finding. What can be read from an
agent's internals is a fact about how that model organizes success and failure
in activation space, and reading it is not the same as being able to act on it.

\bibliography{references}


\end{document}


\maketitle

\appendix

\section{WebShop Baseline Details}

\begin{table}[!ht]
  \caption{WebShop success rates and failure distributions across all five models (1,500 tasks each). Never-bought and near-miss rows are percentages \emph{of that model's failed trajectories}, not of all tasks; the remainder in each column is product mismatch.}
  \centering
  \footnotesize
  \begin{tabular}{lccccc}
    \toprule
    & \rotatebox{90}{Qwen2.5-7B} & \rotatebox{90}{Qwen3-8B} & \rotatebox{90}{Llama-3.1-8B} & \rotatebox{90}{Llama-3.3-70B} & \rotatebox{90}{Qwen2.5-72B} \\
    \midrule
    SR & 22.8\% & 23.7\% & 30.3\% & 28.3\% & 35.1\% \\
    Avg reward & 0.594 & 0.561 & 0.633 & 0.641 & 0.676 \\
    Never bought & 7.5\% & 17.4\% & 12.8\% & 3.9\% & 6.5\% \\
    Near-miss & 69.4\% & 58.6\% & 53.6\% & 67.5\% & 57.0\% \\
    \bottomrule
  \end{tabular}
\end{table}

\section{Cross-Environment Depth Comparison}

\begin{table}[!ht]
  \caption{Best-layer depth (\% of network) across environments. Four of five models peak shallower on ALFWorld.}
  \centering
  \footnotesize
  \begin{tabular}{lccp{1.5cm}}
    \toprule
    Model & WebShop & ALFWorld & Shift \\
    \midrule
    Qwen2.5-7B & 100\% & 89\% & shallower \\
    Qwen3-8B & 78\% & 3\% & dramatically shallower \\
    Llama-3.1-8B & 100\% & 50\% & shallower \\
    Llama-3.3-70B & 95\% & 41\% & dramatically shallower \\
    Qwen2.5-72B & 76\% & 88\% & exception \\
    \bottomrule
  \end{tabular}
\end{table}

\section{Cross-Model Patterns: No Detectable Capability--Readability Relationship}
\label{sec:cross_model}

\begin{figure}[t]
  \centering
  \includegraphics[width=0.95\columnwidth]{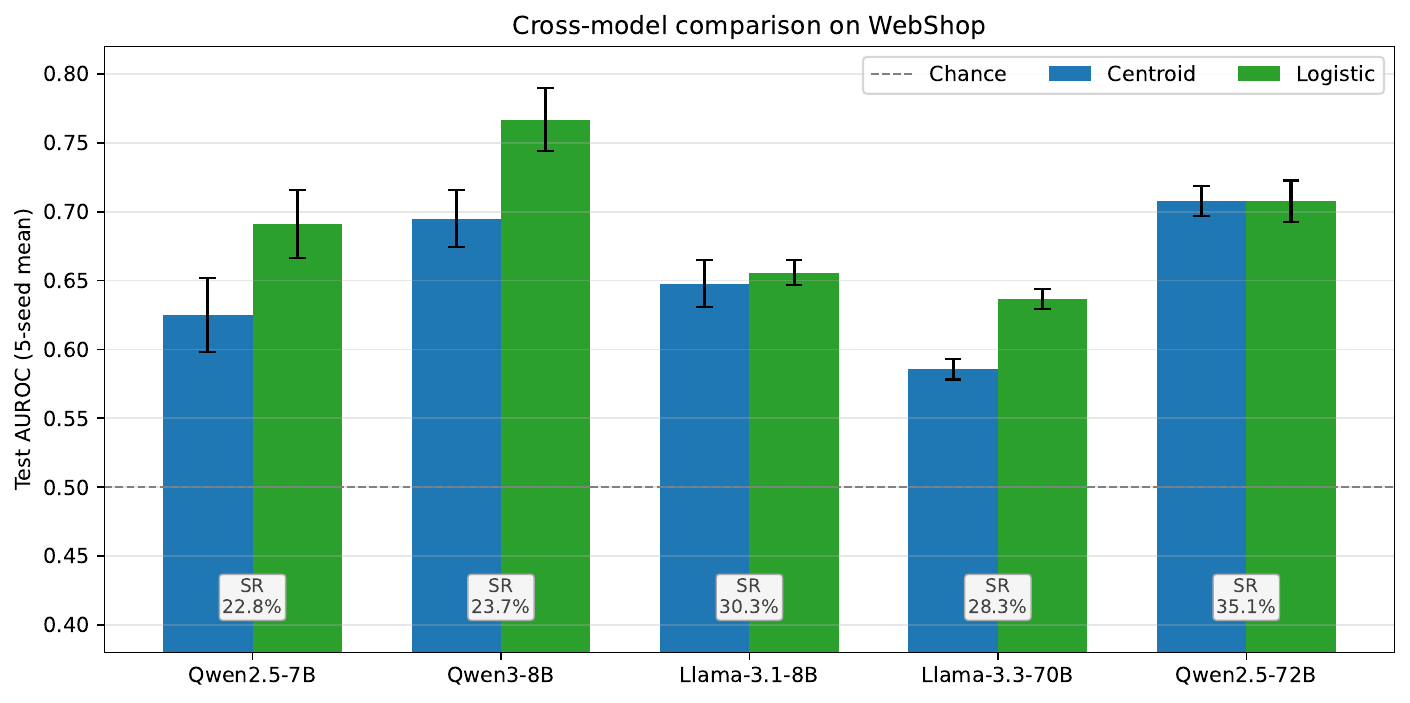}
  \caption{\textbf{Cross-model comparison on WebShop.} Centroid (blue) and logistic (green) AUROC with $\pm$1 std error bars. Dashed line: chance (0.5). Agent SR is annotated below each model. Probe strength does not track agent performance or model scale.}
  \label{fig:cross_model}
\end{figure}

Individual comparisons look suggestive (Figure~\ref{fig:cross_model}): Llama-3.1-8B is the strongest 8B agent on WebShop (30.3\% SR) yet its validated centroid AUROC (0.647) falls below Qwen3-8B's (0.679); within Llama, the 8B model beats the 70B (0.647 vs.\ 0.576); Qwen3-8B's logistic AUROC (0.767) exceeds Qwen2.5-72B's (0.708) at one-ninth the size. Read individually these look like a capability/readability decoupling. But at only five models, individual pairwise comparisons are exactly the kind of anecdote that regresses to noise. The Spearman correlation between agent success rate and centroid AUROC is \textbf{not statistically distinguishable from zero in either direction} (WebShop: $\rho=0.50$, $p=0.39$; ALFWorld: $\rho=0.70$, $p=0.19$), and both point estimates are \emph{positive}, weakly consistent with the unsurprising hypothesis that better agents have somewhat more readable probes. At $n=5$ we can support neither decoupling nor its opposite; the honest statement is that we detect no reliable relationship in either direction, and any single comparison should be read as descriptive.

What the five-model comparison does support does not rest on rank correlations at $n=5$: the environment-dependent depth profile (Section 4.4 of the main paper) and the activation-patching null (Section 4.6 of the main paper) both hold within a single model. These, not the cross-model ranks, are what ground the claim that decodability depends on representational geometry rather than task performance or scale.

\section{Experimental Configuration}

\subsection{WebShop Prompt Template and Action Interface}
\label{sec:webshop-prompt}

The agent is a ReAct-style actor: at every step it receives a system prompt fixed for the
whole episode and a user turn built fresh from the current environment state, and it responds
in a fixed Thought/Action format. The system prompt, taken verbatim from the generation script,
is:

\begingroup
\small
\begin{verbatim}
You are a shopping assistant agent. You are
given a goal instruction describing a
product to find and purchase on an
e-commerce website.

At each step you see the current page.
Respond with:
Thought: <brief reasoning>
Action: <your action>

Available action types:
- search[query]: search for products
- click[element]: click a product, option,
  or button

Tips:
- Search with short category keywords, not
  full goal text
- Do NOT put color or size in search
  queries
- On a product page, select the required
  color and size BEFORE clicking Buy Now
- If required options are missing, go back
  and try another product
\end{verbatim}
\endgroup

The action space has exactly two forms, \texttt{search[query]} and \texttt{click[element]},
where \texttt{element} is drawn from the page's own clickable elements (a product, an option
such as a color or size, ``Buy Now'', ``Next $>$'', ``$<$ Prev'', or ``Back to Search''). The
environment does not expose any other action type.

Each user turn is built as: the goal instruction, then (unless explicitly disabled) an action
history block listing every action taken so far in the episode as \texttt{Step
$i$: \textless action\textgreater}, then the current page observation truncated to 2,000
characters, then the list of valid actions on the current page (capped at 30 entries, joined by
commas). The model's raw response is appended to the conversation as the assistant turn
verbatim, uncleaned.

Action parsing looks for a line matching \texttt{Action:\ <text>} (case-insensitive) in the
model's response and takes the text after it, trimmed of surrounding quotes and whitespace. If
no such line exists, it falls back to searching the raw response for any \texttt{search[...]}
or \texttt{click[...]} substring. The extracted string is matched against the current step's
valid-action list in order: exact match, then case-insensitive match, then (for
\texttt{search}) any search action if the model's query does not exactly match a suggested one,
then (for \texttt{click}) an exact match on the bracketed content, then a fuzzy substring match
on the bracketed content, then specific fuzzy rules for ``buy now'', ``back to search'',
``next $>$'', and ``$<$ prev''. If none of these succeed, parsing fails.

On a parse failure the agent does not stop or retry: it takes a fixed fallback action,
\texttt{click[Back to Search]} if that action is currently valid, otherwise the first action in
the current valid-action list, and the step is logged with a \texttt{parse\_failed} flag and
the model's raw output preserved for audit. The episode continues normally from there. Parse
failures are counted per task and in aggregate; they are a measured quantity in the raw
trajectory logs, not something excluded from the reward computation.

\subsection{ALFWorld Prompt Template and Action Interface}
\label{sec:alfworld-prompt}

The ALFWorld actor follows the same Thought/Action loop with a system prompt adapted to
household actions, taken verbatim from the generation script:

\begingroup
\small
\begin{verbatim}
You are an embodied household assistant.
You are placed in a room and given a
household task to complete (e.g. find an
object, place it somewhere, clean/heat/cool
an object before placing it, examine an
object using a lamp).

You receive a text observation describing
what you see. Each turn, choose ONE action
from the admissible-actions list shown to
you. You can also reason about what to do.

Respond with this exact format:
Thought: <one short sentence of reasoning>
Action: <one of the admissible actions,
  copied verbatim>

Action types you may see:
- go to <receptacle>: walk to a receptacle
- open <receptacle>: open a closed
  receptacle (cabinet, drawer, fridge, etc.)
- close <receptacle>: close it
- take <object> from <receptacle>: pick up
  an object
- put <object> in/on <receptacle>: place a
  held object
- clean <object> with <receptacle>: e.g.
  clean apple with sinkbasin
- heat <object> with <receptacle>: e.g.
  heat mug with microwave
- cool <object> with <receptacle>: e.g.
  cool egg with fridge
- use <object>: use an appliance like a
  lamp
- examine <object>: examine an object
- look: look around current location

Strategy tips:
- Read the goal carefully. Note all
  required objects, conditions
  (clean/hot/cold/lit), and target
  receptacle.
- Search systematically. Common containers:
  cabinets, drawers, fridge, microwave,
  dresser, sink.
- After picking up an object, you must put
  it down to pick up another.
- For clean/heat/cool tasks, perform the
  conditioning before final placement.
- Always pick an action that is in the
  admissible list for this turn.
\end{verbatim}
\endgroup

Unlike WebShop, ALFWorld exposes an explicit admissible-actions list at every step (up to 60
shown), and the action space is whatever that list contains for the current room and inventory
state; there is no fixed enumerable action grammar beyond it. The user turn is built the same
way as WebShop: goal, action history, current observation, then the admissible-actions list.

Parsing again looks for \texttt{Action:\ <text>}, trims it, and matches against the admissible
list by exact case-insensitive match, then by case-insensitive substring match in either
direction. If the response has no \texttt{Action:} line at all, parsing falls back to checking
whether any admissible command appears as a substring anywhere in the raw response text before
giving up. On a parse failure the fallback action is \texttt{look} if it is admissible,
otherwise the first admissible command in the list, again logged with the model's raw output
preserved.

\subsection{Context Management}
\label{sec:context-mgmt}

Both environments use the same truncation procedure once the conversation exceeds the 8,192
token budget (checked by rendering the full chat-templated conversation and counting tokens).
The system prompt (turn 0) and the six most recent turns (the last three Thought/Action
exchanges) are always preserved. If the full conversation exceeds the budget, whole turns are
removed one at a time from the oldest end of the remaining middle section, immediately after
the system prompt, until the conversation fits or no removable turns remain. The action-history
block injected into each user turn is never separately truncated or dropped; because it is part
of the newest (most recent) user turn, it survives until that turn itself would be removed.
Turns are dropped as complete role-content pairs, not truncated mid-turn.

\subsection{Decoding Settings}
\label{sec:decoding}

Generation uses greedy decoding, implemented as \texttt{do\_sample=False} in the local
Hugging Face \texttt{model.generate} call, with \texttt{max\_new\_tokens=256} and
\texttt{pad\_token\_id} set to the tokenizer's end-of-sequence token. No temperature parameter
is passed to this call; ``temperature 0'' in the main paper describes the effective behavior of
greedy decoding, not a literal generation argument. These settings, together with a
\texttt{max\_context} default of 8{,}192 tokens, are identical across every one of the ten
generation scripts used for the five models on both environments; the only argument that
differs between scripts is the Hugging Face model identifier being loaded. The per-episode step
limit is 50 for WebShop and 30 for ALFWorld; an episode that has not terminated by then is
recorded as a failure at whatever reward the environment reports.

\subsection{ALFWorld Task Composition}
\label{sec:alfworld-composition}

The 187-task ALFWorld set is the union of two ALFWorld evaluation splits, run separately. The
out-of-distribution run processed 134 episodes and recorded 96 successes (71.6\% success rate,
per that run's own summary log). The in-distribution run processed 140 episodes and recorded 98
successes (70.0\%). Task identity is defined by the game's object/receptacle configuration
folder, which drops ALFWorld's own trial index; the out-of-distribution split's 134 processed
episodes reduce to 47 distinct configurations under this identity (one configuration run once,
five run twice, and forty-one run three times, i.e.\ $1\!\times\!1 + 5\!\times\!2 +
41\!\times\!3 = 134$), while all 140 in-distribution episodes are already distinct
configurations. The two splits share no configuration in common, so the union is exactly
$47 + 140 = 187$ tasks with no cross-split duplicates removed. This composition, and the
per-model 96/71.6\% and 98/70.0\% split-level success figures, come from the run summaries for
Qwen2.5-72B; the shared 187-task set is reused for the other four models by construction of the
downstream trajectory-collection scripts.

By ALFWorld's own six task types, the 187 tasks break down as: pick\_and\_place\_simple 43,
pick\_clean\_then\_place\_in\_recep 38, pick\_two\_obj\_and\_place 31,
pick\_cool\_then\_place\_in\_recep 32, pick\_heat\_then\_place\_in\_recep 24, and
look\_at\_obj\_in\_light 19.

\subsection{Software Environment}
\label{sec:software-env}

WebShop generation, activation extraction, and probing ran under Python 3.12.8 with
PyTorch 2.9.1 (CUDA 12.8 build), Transformers 4.57.6, Accelerate 1.12.0, AutoAWQ 0.2.9,
scikit-learn 1.8.0, NumPy 2.2.6, and SciPy 1.17.0, plus the \texttt{gym} 0.26.2 environment
interface used by the WebShop codebase. ALFWorld generation and extraction ran under a separate
Python 3.10.20 environment with the \texttt{alfworld} package version 0.4.2, PyTorch 2.9.1
(CUDA 12.8), Transformers 4.57.6, Accelerate 1.12.0, AutoAWQ 0.2.9, scikit-learn 1.7.2,
NumPy 2.2.6, and SciPy 1.15.3. Both environments load AWQ-quantized checkpoints through the
same Transformers integration and apply an identical compatibility shim at import time
(aliasing a renamed activation class) required for AutoAWQ to load under this Transformers
version. These are the package versions recorded in the environments used to run the code in
this repository; no dated environment lockfile from the original generation runs was found, so
this reflects the environment as configured at the time of this audit rather than a
contemporaneous snapshot.

\subsection{Hardware and Compute}
\label{sec:hardware}

All runs used a single machine with 8 NVIDIA RTX A6000 GPUs (49~GB usable memory each).
Activation extraction wall-clock time, read directly from each extraction run's log, is
available for five of the ten model-environment cells: WebShop Llama-3.3-70B-AWQ, 15{,}573
rows, 12.25~h; ALFWorld Qwen2.5-7B, 4{,}533 rows, 13.8~min; ALFWorld Qwen3-8B, 3{,}849 rows,
12.0~min; ALFWorld Llama-3.1-8B, 5{,}045 rows, 14.8~min; ALFWorld Llama-3.3-70B-AWQ, 3{,}847
rows, 2.6~h. These are single-process wall-clock times, not corrected for GPU count. Extraction
time for the remaining five cells (WebShop Qwen2.5-72B, Qwen2.5-7B, Qwen3-8B, and Llama-3.1-8B)
and end-to-end agent rollout (generation) time for any cell were not found in a log file and
are not reported here rather than estimated.

\subsection{Probing Implementation}
\label{sec:probing-impl}

The probed representation at every layer is the hidden state at the last token position of the
tokenized prompt: each prompt is tokenized and run through the model as a single unpadded
example (batch size 1, no padding), so index $-1$ of the resulting hidden-state tensor is
unambiguous and always corresponds to the final real token of the prompt text, never a padding
token. Activations are stored to disk in half precision (\texttt{float16}); every probing and
statistical script upcasts to \texttt{float32} before computing centroid directions, fitting
classifiers, or scoring AUROC. No normalization (no L2-normalization, no mean-centering beyond
the centroid subtraction itself) is applied to the raw activation vectors before the class
means are computed; only the resulting difference-of-means direction vector is normalized to
unit length, and only at scoring time, when a held-out point's projection is computed as
$(h - \mu) \cdot \hat{d}$ with $\hat{d} = d / \lVert d \rVert$.

The logistic regression probe reported alongside the centroid probe throughout the main paper
is a scikit-learn pipeline of \texttt{StandardScaler} (features standardized to zero mean, unit
variance on the training split) followed by \texttt{LogisticRegression} with solver
\texttt{lbfgs}, \texttt{max\_iter=500}, \texttt{class\_weight=\textquotesingle
balanced\textquotesingle}, and the library default regularization strength (\texttt{C=1.0},
L2 penalty); \texttt{random\_state=42} fixes the solver's internal tie-breaking and is not the
task-split seed.

The nonlinear probe used for the near-miss ceiling check (Section 4.3 of the main paper) is a
scikit-learn \texttt{MLPClassifier} with a single hidden layer of 128 ReLU units, L2 penalty
\texttt{alpha=1e-3}, the library default \texttt{adam} optimizer at its default initial learning
rate, early stopping enabled with \texttt{n\_iter\_no\_change=10} and \texttt{max\_iter=300},
and features standardized by a preceding \texttt{StandardScaler} in the same pipeline. It was
trained and evaluated on the same task-level stratified split and the same five seeds
$\{42, 123, 456, 789, 2024\}$ used everywhere else in the paper, with a fresh model fit per
seed; the reported standard deviation is the sample standard deviation of the five resulting
per-seed test AUROC values.

The layer used at test time is selected on a held-out 60/20/20 task-level train/validation/test
split, five seeds: the centroid probe is refit at every layer on the training split, the layer
maximizing AUROC on the validation split is selected, and test AUROC is reported only at that
fixed layer. This is the \emph{Validated} row throughout the main paper's tables. The
\emph{Leaky} row in the same tables reproduces the uncorrected alternative, selecting the layer
by argmax test AUROC directly, for comparison. The \emph{Traj.-level} row refits the centroid on
train plus validation at the validated layer, scores every test-split step, and aggregates each
trajectory to the mean of its own step scores before computing AUROC, one data point per
trajectory rather than one per step. A test-split trajectory that contributes zero steps to the
test partition (possible when, for instance, truncation or extraction skipped every one of its
steps) is excluded entirely from that seed's trajectory-level AUROC rather than imputed; it
contributes neither a positive nor a negative data point. A trajectory with exactly one
test-split step needs no special case: the mean of a single value is that value, so it is scored
directly from its one step.

\subsection{Failure-Type Labels}
\label{sec:failure-type-labels}

Exploration failure: no buy action. Product mismatch: bought, $r < 0.4$. Near-miss:
$0.4 \leq r < 1.0$.

\subsection{Online Detection}
\label{sec:online-detection-config}

41 thresholds swept across the score range. Tested on Qwen2.5-72B (F1 0.789, 99.5\% early) and
Qwen3-8B (F1 0.867, 100\% early).

\subsection{Task-Difficulty Confound (C5)}
\label{sec:c5-config}

Difficulty for a given probed model is the fraction of the \emph{other four} models (of five
total) that failed a task, computed only over the 1,500 tasks with a recorded outcome for all
five models. Terciles are defined on the discrete leave-one-out difficulty values
\{0, .25, .5, .75, 1\} directly (easy: $\leq$.25; medium: .5--.75; hard: 1.0) rather than by
quantile, since difficulty is heavily right-skewed (53\% of tasks at the ceiling) and quantile
terciles collapse the hardest stratum to empty. Reported for Qwen2.5-72B/WebShop, layer 79,
trajectory-level score, 5 seeds.

\subsection{Action-Type Table}
\label{sec:action-type-config}

Recomputed for all five models (Table 3 of the main paper); prior to this revision only
Qwen2.5-72B had a corresponding analysis. Each model's own validated best layer
(Section~\ref{sec:probing-impl} above), single seed 42, \texttt{click\_product}-restricted
centroid probe vs.\ a one-hot action-type-only logistic baseline, matching the original
72B-only protocol. Section~\ref{sec:per-cell} reports how this layer value was determined and
flags a discrepancy between it and the validated-at-seed-42 layer used elsewhere in this
supplement.

\subsection{Probing Pipeline (Pseudocode)}
\label{sec:pseudocode-probing}

Algorithm~\ref{alg:probing} summarizes the layer-selection and trajectory-scoring pipeline
described in Section~\ref{sec:probing-impl}, at the level of the steps involved rather than as
executable code.

\begin{algorithm}[!ht]
\caption{Validated layer selection and trajectory-level scoring, one seed}
\label{alg:probing}
\begin{algorithmic}[1]
\State Split tasks 60/20/20 into train, validation, test at the given seed
\For{each layer $\ell$ in the model}
  \State Fit class centroids $\mu_{\text{succ}}, \mu_{\text{fail}}$ on train activations at $\ell$
  \State Score validation steps by projecting onto the centroid difference direction
  \State Record validation AUROC at $\ell$
\EndFor
\State Select $\ell^\ast \gets \arg\max_\ell$ validation AUROC
\State Refit class centroids at $\ell^\ast$ on train $\cup$ validation
\State Score every test-split step at $\ell^\ast$
\For{each test trajectory}
  \If{it has at least one scored test step}
    \State Aggregate its score as the mean of its own step scores
  \EndIf
\EndFor
\State Compute AUROC over the resulting trajectory-level scores and labels
\end{algorithmic}
\end{algorithm}

\subsection{Patch and Replay (Pseudocode)}
\label{sec:pseudocode-patching}

Algorithm~\ref{alg:patching} summarizes the causal-intervention procedure described in
Section~\ref{sec:patching-tokenization} and Section~\ref{sec:patching-detail}'s
replay-and-continue subsection, for one matched recipient/donor pair at recipient step $N$.

\begin{algorithm}[!ht]
\caption{Patch and replay, one pair}
\label{alg:patching}
\begin{algorithmic}[1]
\State Reset the environment to the recipient's task
\For{step $s = 0$ to $N-1$}
  \State Step the environment with the recipient's recorded action at $s$
\EndFor
\State Build the donor's chat-templated conversation up to its own matched step
\State Run one forward pass on the donor conversation and read its hidden state(s)
\State Register a forward hook that overwrites the target layer's last-token output with the donor hidden state
\State Build the recipient's chat-templated conversation at step $N$ and generate one response
\State Remove the hook
\State Parse the generated action, falling back on a parse failure as in normal rollout
\State Step the environment with the resulting action
\While{episode not done and step budget not reached}
  \State Generate, parse, and step normally (unpatched)
\EndWhile
\State \Return final reward
\end{algorithmic}
\end{algorithm}

\section{Limitations}
\label{sec:limitations}

\paragraph{White-box access.}
The method reads hidden states at every layer, and the patching experiments
write into the forward pass. Both require open weights, so the analysis applies
to open-weight models by construction. Whether frontier closed-source systems
organize success and failure in activation space the same way lies outside what
activation probing can test, and we make no claim about them.

\paragraph{Two environments.}
We evaluate WebShop and ALFWorld and find that probing behavior differs
substantially between them: best-probe depth shifts by over 40 percentage
points for three of five models, and the confound structure is not the same in
the two settings. That environment dependence is itself one of our results, but
it also means we would not assume the pattern extends to web browsing, code
generation, or multi-agent settings without re-running the full protocol there.

\paragraph{Granularity of the signal.}
The representation captures coarse trajectory quality rather than fine-grained
correctness. Near-misses sit near the decision boundary at 0.575, and a
nonlinear probe confirms this is a property of the representation rather than
of linear decoding (Section 4.3 of the main paper). The probe distinguishes a
lost trajectory from a successful one; it does not distinguish a subtly wrong
purchase from a correct one.

\paragraph{Output-distribution comparison.}
We establish that the signal is computed during the forward pass rather than
inherited from the input text (Sections 4.1 and 4.2 of the main paper). We do not compare it against output-distribution
measures such as token entropy or sequence log-probability at each decision
step. Whether the internal representation carries information beyond what the
output distribution already exposes is a natural next question, and we leave it
open.

\paragraph{Sample size.}
Two estimates rest on limited data, and we qualify both where they are
reported rather than only here: the Llama-3.1-8B ALFWorld cell, whose validated
AUROC and selected layer are unstable across seeds
(Section 4.4 of the main paper), and the broad activation-patching test, which
rests on nine matched pairs (Section 4.6 of the main paper).

\paragraph{Quantization.}
Llama-3.3-70B-AWQ consistently yields weaker probes than Llama-3.1-8B, and we
cannot separate the effect of AWQ quantization from genuine differences between
the two models.

\section{Per-Cell Detail}
\label{sec:per-cell}

Table~\ref{tab:layers-per-seed} gives the validated best layer selected on each of the five
seeds, for all ten model-environment cells, alongside each cell's total task count and
class balance. The layer sweep for a given cell always covers every layer of that model,
indexed so that layer 0 is the input embedding and the last layer index equals the model's
transformer block count: 29 layers (28 blocks) for Qwen2.5-7B, 37 layers (36 blocks) for
Qwen3-8B, 33 layers (32 blocks) for Llama-3.1-8B, and 81 layers (80 blocks) for both
Llama-3.3-70B and Qwen2.5-72B.

The main paper's claim that the ALFWorld Llama-3.1-8B selected layer ranges from 0 to 18 across
seeds is visible directly in the table: its five selections are 15, 18, 11, 0, and 10. For
contrast, several cells select the same layer, or adjacent layers, on every seed: WebShop
Llama-3.1-8B selects 32, 32, 32, 31, 32, and WebShop Qwen2.5-72B selects 79, 79, 79, 80, 78.

ALFWorld Qwen2.5-72B is also visibly unstable by layer selection (8, 79, 79, 70, 35, spanning
71 of 81 layers), which the main paper does not call out by name; we note it here since the
table makes it directly inspectable either way. The main paper's Section 4.4 describes the
other four ALFWorld cells besides Llama-3.1-8B as comparatively stable, and on the metric that
sentence appears to be about, the validated AUROC's standard deviation across seeds, that
reading holds: Qwen2.5-72B's ALFWorld AUROC standard deviation is 0.048, close to
Qwen2.5-7B's 0.059, Qwen3-8B's 0.027, and Llama-3.3-70B's 0.028, and clearly below
Llama-3.1-8B's 0.107. Read as a claim about layer-selection stability rather than AUROC
stability, the same sentence would not hold for Qwen2.5-72B, whose selected layer swings across
most of the network just as Llama-3.1-8B's does, while its AUROC happens to stay in a narrow
band across that swing. Both readings are defensible from the data; they are simply answers to
different questions, and the main paper's own wording (``comparatively stable'', in a paragraph
about AUROC estimates) supports the AUROC reading.

A second discrepancy involves Qwen3-8B specifically. The main paper's Table 3 (the action-type
analysis, Section 4.1) reports each model's own validated best layer at seed 42, and gives 36
for Qwen3-8B. Table~\ref{tab:layers-per-seed} here, built from the validated 60/20/20 split at
seed 42, gives 33 for the same model and cell. Checking the other four models against Table 3's
values the same way (Qwen2.5-7B 27, Llama-3.1-8B 32, Llama-3.3-70B 80, Qwen2.5-72B 79) finds no
disagreement, but this is not because Table 3 is using the validated-at-seed-42 layer for those
four either: for each of them, the validated-at-seed-42 layer and the most common layer among
the five \emph{leaky} (argmax-on-test) per-seed selections happen to coincide, so the two
possible sources are indistinguishable there. Qwen3-8B is the one cell where they diverge, and
the value the layer used for this model's row in the underlying analysis matches the leaky
selections' most common value (leaky per-seed layers 36, 34, 35, 36, 10, mode 36) rather than
the validated seed-42 layer (33). The main paper's own text describes Table 3 as using ``each
model's own best validated layer (single seed 42)''; the traceable evidence is that the layer
actually used is the mode of the five leaky per-seed selections, which for four of five models
is indistinguishable from the validated seed-42 layer and for Qwen3-8B is not. We report this
rather than resolve it: both 36 and 33 are real, traceably computed values, and the discrepancy
is about which one the main paper's Table 3 caption accurately describes, not about either
number being wrong.

\begin{table*}[t]
  \caption{Validated best layer per seed, all ten model-environment cells (seeds
  42, 123, 456, 789, 2024 in table order). $N$ is total tasks, S/F is success/failure count.}
  \centering
  \small
  \begin{tabular}{llccccccccc}
    \toprule
    Env & Model & Layers in sweep & $N$ & S & F & \multicolumn{5}{c}{Validated layer, seed 1--5} \\
    \midrule
    WebShop  & Qwen2.5-7B    & 29 & 1500 & 342 & 1158 & 27 & 27 & 27 & 28 & 27 \\
    WebShop  & Qwen3-8B      & 37 & 1500 & 356 & 1144 & 33 & 1  & 34 & 34 & 34 \\
    WebShop  & Llama-3.1-8B  & 33 & 1500 & 454 & 1046 & 32 & 32 & 32 & 31 & 32 \\
    WebShop  & Llama-3.3-70B & 81 & 1500 & 424 & 1076 & 80 & 79 & 1  & 1  & 80 \\
    WebShop  & Qwen2.5-72B   & 81 & 1500 & 526 & 974  & 79 & 79 & 79 & 80 & 78 \\
    ALFWorld & Qwen2.5-7B    & 29 & 187  & 65  & 122  & 21 & 27 & 19 & 28 & 27 \\
    ALFWorld & Qwen3-8B      & 37 & 187  & 102 & 85   & 14 & 36 & 36 & 26 & 19 \\
    ALFWorld & Llama-3.1-8B  & 33 & 187  & 28  & 159  & 15 & 18 & 11 & 0  & 10 \\
    ALFWorld & Llama-3.3-70B & 81 & 187  & 107 & 80   & 26 & 34 & 35 & 34 & 27 \\
    ALFWorld & Qwen2.5-72B   & 81 & 187  & 131 & 56   & 8  & 79 & 79 & 70 & 35 \\
    \bottomrule
  \end{tabular}
  \label{tab:layers-per-seed}
\end{table*}

Per-seed test AUROC (as opposed to the five-seed mean and standard deviation reported
throughout the main paper) was not saved to a result file for nine of the ten cells; the
analysis that produces Table~\ref{tab:layers-per-seed}'s cell-level statistics keeps the
per-seed layer selections but aggregates AUROC to mean and standard deviation before writing its
output, and no other analysis recomputes the same ten-cell sweep with per-seed AUROC retained.
We do not recompute it here.

One exception exists. An earlier, single-cell version of this analysis for Qwen2.5-72B on
WebShop (predating the ten-cell analysis and matching its validated mean and standard deviation
for this cell exactly, 0.7028 mean and 0.0129 std) did retain per-seed values. Its five
validated test AUROC values, in the same seed order as Table~\ref{tab:layers-per-seed}, are
0.685, 0.712, 0.709, 0.690, and 0.718.

Test split sizes (trajectories, steps, and the positive/negative counts within the test split
specifically, per seed) were likewise not saved for any cell; only the cell-level totals in
Table~\ref{tab:layers-per-seed} ($N$, S, F, counted over the full dataset before splitting) are
available from a file.

\section{Activation Patching: Pair Selection and Full Results}
\label{sec:patching-detail}

\subsection{Pair Selection}

Donor and recipient candidates are drawn from the same 1,500-task Qwen2.5-72B WebShop
trajectory set used for probing. A step is a patching candidate if its action falls into one of
five categories (search, navigation, click on a product, click on an option, or buy), determined
by the same action-classification rule used for the main paper's action-identity control
(Section 4.1). Failing-trajectory steps are recipient candidates and successful-trajectory steps
are donor candidates. Within an action type, every failing candidate is paired against every
successful candidate and the pairs are sorted by the absolute difference in prompt token count;
pairs are then taken greedily in order of increasing token difference, skipping any pair that
would reuse a recipient or donor step already claimed by an earlier pair, until either the
requested number of pairs is reached or the candidate pool is exhausted. Token counts for
matching are computed on the reconstructed chat-templated conversation, not the raw extraction
text (Section~\ref{sec:patching-tokenization} confirms this is also the representation used for
the patch itself).

For the single-layer, mixed-step setting, an initial mining pass allowed a token-count
difference of up to 200 and requested up to 4 pairs per action type from the full trajectory
set (any step index), finding candidate pools of 3{,}415 failing / 790 successful (search),
3{,}397 / 369 (navigation), 1{,}816 / 670 (click on a product), 1{,}304 / 623 (click on an
option), and 884 / 526 (buy), and mining 4 matched pairs per type, 20 in total. From these 20,
12 were selected at random (fixed seed) for the live-environment test, 3 click-on-a-product,
3 buy, 2 search, 2 navigation, and 2 click-on-an-option pairs.

For the broad, early-step setting, mining was restricted to steps at index 0 or 1 and the
token-count threshold was loosened to 300 (shorter, more uniform prompts at these early steps
make a tighter threshold unnecessary). This pass found only 974 failing / 526 successful early
candidates for search, 273 / 88 for navigation, and 701 / 438 for click-on-a-product, and found
no early-step candidates at all for click-on-an-option or buy, both of which are actions that
by construction tend to occur later in a trajectory. Three pairs were mined per available type
(search, navigation, click-on-a-product), for the 9 pairs used; no random subselection was
needed since exactly 9 were mined.

\subsection{Tokenization of Donor and Recipient States}
\label{sec:patching-tokenization}

Both the donor hidden state and the recipient forward pass it is written into are computed from
the same chat-templated representation, the reconstructed multi-turn conversation (system
prompt plus the recorded history) rendered through the tokenizer's chat template, not the raw
single-turn text used to build the activation tensors that back the paper's probing results.
This matters because a donor state computed under a different tokenization than the recipient
pass receiving it would give the null causal result a mundane explanation unrelated to the
paper's causal claim.

For the single-layer, mixed-step setting: the donor state is computed by rebuilding the
conversation up to the donor's step from its recorded history and passing that chat-templated
conversation through a forward pass to read off the hidden state. The recipient forward pass,
in the live-continuation loop, renders the same kind of chat-templated conversation before
tokenizing and generating; the patch hook is registered immediately before that generation call
and removed immediately after.

For the broad, early-step setting, donor and recipient states are computed the same way, with
the only difference being that the donor's hidden state is read from multiple layers at once
rather than one.

Both the donor-state helper and the recipient's own generation path branch on an explicit
chat-formatting flag, and every donor call site in both settings uses the chat-templated branch;
the recipient side has no alternative path, since it must produce a chat-formatted prompt to
generate a parseable in-format action regardless. This was confirmed by direct inspection of
the implementation.

\subsection{Replay-and-Continue Procedure}

For a chosen pair and recipient step $N$: the environment is reset to the recipient's task and
the recipient's own recorded actions for steps $0$ through $N-1$ are replayed by calling the
environment's step function with each recorded action string in order, verbatim, with no
validity check against the current step's valid-action list before calling it. WebShop's task
ordering and search index are static, so a recipient replayed against its own task deterministically
reaches the same environment state it reached in the original run, and the recorded action that
was valid then is expected to be valid again; the code does not special-case what happens if a
replayed action were rejected by the environment, since this situation was not observed to
arise; the replay-fidelity check below is the empirical test for this per pair. If the episode
ends during replay (for instance because a shorter max-step budget is reached), the pair is
recorded as an error and excluded from the summary statistics.

After replay, step $N$ is generated live: the conversation is rebuilt from the same recorded
history plus the current observation, chat-templated, and passed through the model once. In the
control condition this forward pass is unpatched. In the patched condition the layer hook
described in Section~\ref{sec:patching-tokenization} is active for this one forward pass only
and is removed immediately afterward, so every subsequent step, including the rest of step
$N$'s own continuation, generates and acts normally. From step $N$ onward the loop is identical
to ordinary generation: parse the action, fall back on a parse failure exactly as in normal
rollout (Section~\ref{sec:webshop-prompt}), step the environment, and repeat until the episode
ends or the step budget (50) is reached.

Replay fidelity, the check that this procedure reproduces the original recorded reward when
unpatched, is exact for the single-layer setting: the mean absolute difference between the
unpatched control's reward and the originally recorded reward is 0.0 across all 12 pairs. It is
not exact for the broad, early setting, where patching happens at step 0 or 1 and more of the
trajectory is therefore regenerated live rather than replayed from the record: one of the 9
pairs (a navigation pair, recipient task 1048) diverges, with the control reward reaching 0.667
against an original recorded reward of 0.333, giving a mean absolute deviation of 0.037 across
the 9 pairs.

\subsection{Full Pair List}

Table~\ref{tab:patch-pairs-single} lists all 12 single-layer, mixed-step pairs and
Table~\ref{tab:patch-pairs-broad} lists all 9 broad, early-step pairs, each with the recipient's
originally recorded reward and the control and patched rewards obtained from the procedure
above. Rewards are on the $[0,1]$ scale used throughout the main paper. Task numbers are the
WebShop task indices used internally by the trajectory files.

\begin{table*}[t]
  \caption{All 12 single-layer, mixed-step patching pairs. Rec./Don.\ give task index and step.}
  \centering
  \small
  \begin{tabular}{lccccc}
    \toprule
    Action type & Recipient (task/step) & Donor (task/step) & Orig.\ reward & Control & Patched \\
    \midrule
    click on a product & 1003 / 4  & 1274 / 1 & 0.000 & 0.000 & 0.000 \\
    click on a product & 1000 / 1  & 1411 / 5 & 0.667 & 0.667 & 0.667 \\
    click on a product & 1004 / 1  & 986 / 3  & 0.333 & 0.333 & 0.333 \\
    buy                 & 1004 / 3  & 772 / 2  & 0.333 & 0.333 & 0.333 \\
    buy                 & 1003 / 5  & 804 / 3  & 0.000 & 0.000 & 0.000 \\
    buy                 & 10 / 6    & 215 / 3  & 0.800 & 0.800 & 0.800 \\
    search              & 10 / 3    & 1436 / 4 & 0.800 & 0.800 & 0.800 \\
    search              & 1003 / 0  & 186 / 0  & 0.000 & 0.000 & 0.000 \\
    navigation          & 1003 / 2  & 262 / 2  & 0.000 & 0.000 & 0.000 \\
    navigation          & 1011 / 18 & 456 / 1  & 0.750 & 0.750 & 0.750 \\
    click on an option  & 1008 / 4  & 1071 / 5 & 0.667 & 0.667 & 0.333 \\
    click on an option  & 1009 / 2  & 884 / 33 & 0.800 & 0.800 & 0.800 \\
    \bottomrule
  \end{tabular}
  \label{tab:patch-pairs-single}
\end{table*}

\begin{table*}[t]
  \caption{All 9 broad, early-step (step $\leq 1$) patching pairs.}
  \centering
  \small
  \begin{tabular}{lccccc}
    \toprule
    Action type & Recipient (task/step) & Donor (task/step) & Orig.\ reward & Control & Patched \\
    \midrule
    search              & 10 / 0   & 1246 / 0 & 0.800 & 0.800 & 0.800 \\
    search              & 1000 / 0 & 1034 / 0 & 0.667 & 0.667 & 0.667 \\
    search              & 1003 / 0 & 186 / 0  & 0.000 & 0.000 & 0.000 \\
    navigation          & 1012 / 1 & 249 / 1  & 0.000 & 0.000 & 0.000 \\
    navigation          & 1046 / 1 & 1079 / 1 & 0.333 & 0.333 & 0.333 \\
    navigation          & 1048 / 1 & 43 / 1   & 0.333 & 0.667 & 0.667 \\
    click on a product & 1000 / 1  & 395 / 1  & 0.667 & 0.667 & 0.667 \\
    click on a product & 1003 / 1  & 682 / 1  & 0.000 & 0.000 & 0.000 \\
    click on a product & 1005 / 1  & 63 / 1   & 0.667 & 0.667 & 0.667 \\
    \bottomrule
  \end{tabular}
  \label{tab:patch-pairs-broad}
\end{table*}

Only one pair (single-layer, click-on-an-option, recipient task 1008) shows any difference
between control and patched reward, and it is a decrease (0.667 to 0.333), counted as the single
``worsened'' outcome reported in Section 4.6 of the main paper. No pair in either table shows
patching improving the recipient's reward.

\section{Statistical Procedures}
\label{sec:statistics}

This section spells out each significance test and interval used in the main paper: what is
compared, the null hypothesis, the sample size, and any correction for multiple comparisons.
None of the numeric results below are new; they restate, with full procedural detail, tests
already reported in the main paper.

\paragraph{Temporal computation gap (Section 4.2 of the main paper, Table 2).} At each of five
step buckets (steps 0, 1, 2, 3, and 4-5 pooled), the main paper compares layer-79 centroid AUROC
against layer-0 centroid AUROC on Qwen2.5-72B/WebShop, using the five per-seed gap values
(layer-79 AUROC minus layer-0 AUROC) at that bucket. The test is a paired one-sample $t$-test
against a null hypothesis of zero mean gap, with $n=5$ (one paired observation per seed) at
each bucket, two-sided, Bonferroni-corrected for the five buckets tested (raw $p$-value
multiplied by 5, clipped at 1.0). Table~\ref{tab:temporal-ttest} gives the $t$-statistic, raw
$p$-value, and corrected $p$-value at each bucket. The corrected values reproduce the main
paper's reported $p=0.002$, $0.016$, and $0.003$ at buckets 2, 3, and 4-5, and $p=1.0$ at
buckets 0 and 1, to three decimal places.

\begin{table}[!ht]
  \caption{Paired one-sample $t$-test on the layer-79-minus-layer-0 AUROC gap, per step bucket,
  Qwen2.5-72B/WebShop, $n=5$ seeds. $p_{\text{corr}}$ is Bonferroni-corrected for 5 buckets.}
  \centering
  \footnotesize
  \begin{tabular}{lcccc}
    \toprule
    Step bucket & Mean gap & $t$ & $p$ (raw) & $p_{\text{corr}}$ \\
    \midrule
    0   & $-0.029$ & $-1.51$ & 0.205 & 1.000 \\
    1   & $+0.027$ & $1.53$  & 0.201 & 1.000 \\
    2   & $+0.065$ & $10.46$ & 0.0005 & 0.002 \\
    3   & $+0.120$ & $6.29$  & 0.003 & 0.016 \\
    4-5 & $+0.117$ & $9.63$  & 0.0007 & 0.003 \\
    \bottomrule
  \end{tabular}
  \label{tab:temporal-ttest}
\end{table}

\paragraph{Spearman correlations (Section C of this supplement).} Two correlations are
reported, one per environment, each comparing five values: the five models' agent success rate
against their five validated centroid AUROC values (WebShop) or the same pair on ALFWorld. These
correlations are not in the main paper; they appear only in Section C of this supplement,
Cross-Model Patterns. The null hypothesis in both cases is zero rank correlation; $n=5$, one
point per model, no multiple comparison correction is applied since the two environments are
reported as separate, independent tests rather than a family. A leave-one-out difficulty
confound check in the main paper (Section 4.1) uses a separate Spearman correlation with a
different pair of variables (probe score against task difficulty) and is not the same test as
this one.

\paragraph{Clopper--Pearson intervals (Section 4.6 of the main paper).} For each
patching setting (single-layer, 12 pairs; broad, 9 pairs), the fraction of pairs whose reward
improved after patching is reported with an exact two-sided Clopper--Pearson confidence
interval at the 95\% level. This is a binomial proportion interval; it treats each pair as one
Bernoulli trial (improved or not) and does not assume a normal approximation, which matters
given the small pair counts and, for the single-layer setting, the fact that the observed
count of improvements is 0.

\paragraph{Sign test (Section 4.6 of the main paper).} An exact two-sided binomial sign test
compares the number of pairs that improved after patching against the number that worsened,
excluding tied (unchanged) pairs, under a null hypothesis that improvements and worsenings are
equally likely. With 0 improved and 1 worsened (single-layer) and 0 improved and 0 worsened
(broad, all 9 pairs tied), the broad setting has no non-tied pairs for this test to use.

\paragraph{Bootstrap confidence interval on mean reward delta (Section 4.6 of the main paper).}
The 95\% confidence interval on the mean patched-minus-control reward delta is computed by
resampling. The unit of resampling is the matched pair, not the individual reward score: each
of 20,000 resamples draws, with replacement, a full set of pairs (12 for the single-layer
setting, 9 for the broad setting) from the original set of pairs, computes the mean delta on
that resample, and the reported interval is the empirical 2.5th and 97.5th percentile of the
20,000 resulting means. Resampling pairs rather than the two reward columns independently
preserves the control-patched pairing within each resampled draw.

\section{Analyses Not Reported in the Main Paper}
\label{sec:unreported}

\paragraph{Four-class failure-type probe.} Beyond the binary centroid AUROC of each failure
type against success reported in the main paper's failure-type decomposition
(Section 4.3), a four-way multinomial logistic regression probe was trained directly on the
same layer-79 Qwen2.5-72B/WebShop activations, classifying every trajectory as success,
near-miss, product mismatch, or exploration failure in one model rather than three separate
binary comparisons. It used the library default \texttt{lbfgs} solver, balanced class weights,
\texttt{max\_iter=2000}, an 80/20 task-level stratified split, and the same five seeds used
throughout the paper (1,200 train tasks and 300 test tasks per seed, with per-class test counts
of 105 success, 134 near-miss, 43 product mismatch, and 18 exploration failure).

Five-seed mean overall accuracy is 0.436 (std 0.015) against a 4-class random baseline of 0.25,
and five-seed mean macro one-versus-rest AUROC is 0.661 (std 0.011) against a chance level of
0.5. Broken down by class, one-versus-rest AUROC is 0.646 for success, 0.585 for near-miss,
0.603 for product mismatch, and 0.810 for exploration failure, consistent with the ordering
already reported in the main paper's binary comparisons. The row-normalized confusion matrix
shows that product mismatch trajectories are misclassified as near-miss 46.7\% of the time
(more often than they are correctly classified, at 19.4\%), and near-miss trajectories are
misclassified as success 28.3\% of the time; exploration failure is the only class the model
recovers correctly more than half the time (50.6\%). This is consistent with, and adds
inspectable detail to, the main paper's claim that near-miss and product-mismatch trajectories
occupy overlapping regions of the representation while exploration failure is cleanly separable.
